\pdfoutput=1

\documentclass[11pt]{article}

\usepackage[main=british]{babel}

\useshorthands*{"}
\defineshorthand{"-}{\babelhyphen{hard}}

\usepackage[preprint]{acl}

\usepackage{times}
\usepackage{latexsym}

\usepackage[T1]{fontenc}

\usepackage[utf8]{inputenc}

\usepackage{microtype}

\usepackage{inconsolata}

\usepackage{graphicx}

\usepackage{array}
\usepackage{multirow}
\usepackage{float}
\usepackage{array}

\usepackage{tikz, tabularx,colortbl}
\usetikzlibrary{positioning, arrows.meta, backgrounds, fit, tikzmark, calc}
\usepackage{geometry}
\usepackage{booktabs}
\usepackage{pifont} 

\newcommand{\gtick}{\textcolor{green!60!black}{\ding{52}}}

\usepackage{enumitem}

\title{On the Limits of Synthetic Compositionality Benchmarks for Morphological Generalization}

\author{  Kätriin Kukk \quad Jenny Kunz \quad Marco Kuhlmann \\ [\smallskipamount]
  Department of Computer and Information Science \\
  Linköping University \\
  \texttt{firstname.lastname@liu.se} \\}

\begin{document}
\maketitle
\begin{abstract}
Investigations into the ability of neural networks to generalize compositionally have led to wildly differing findings. For natural language in particular, conclusions are further complicated by the fact that most generalization research has studied datasets synthetically generated from rules. In this work, we propose a generalization benchmark derived from a natural language corpus. To test whether language models learn the meanings of symbols and can combine them in new ways, we focus on morphemes, the smallest meaningful units of words, and look at two morphologically different languages, Estonian and Swedish. We find that prior methods proposed for creating compositionality benchmarks are less effective and lead to noisier results when applied to natural language, sometimes requiring substantial modification to apply at all. We apply the proposed benchmark to gain insight into the question of whether Mixture-of-Experts models with their conditional-computation design demonstrate improved morphological generalization ability compared to dense models, as would be expected from a specialized modular system. We compare dense and MoE variants of recent state-of-the-art language model families, finding no systematic differences between the two, suggesting that architectural modularity alone does not improve morphological compositional generalization.




\end{abstract}

\section{Introduction} \label{section_intro}

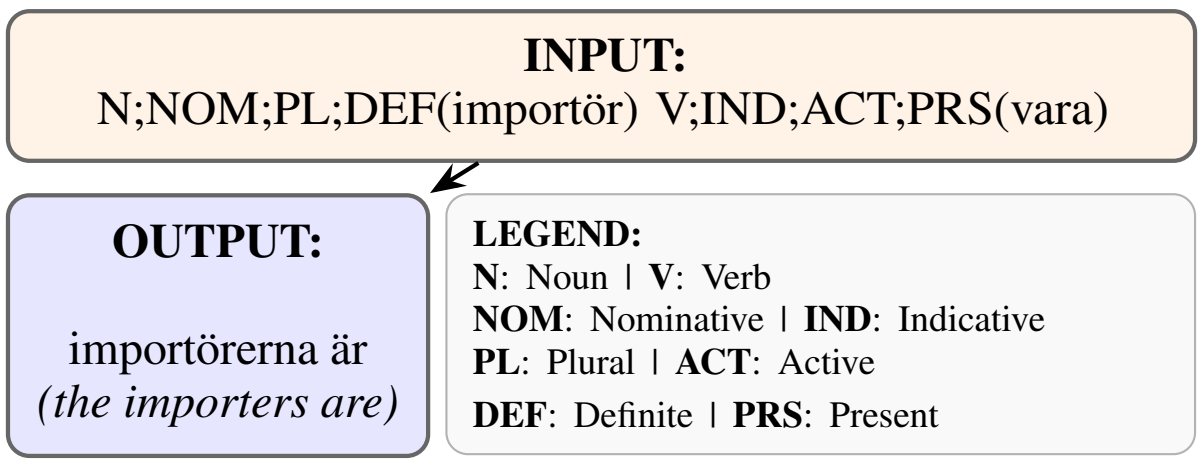
\begin{figure}[tbhp]
\small
\begin{tikzpicture}[
    wordbox/.style={
        rectangle,
        draw=black!60,
        fill=blue!10,
        thick,
        rounded corners=1ex,
        align=center,
        minimum width=2cm,
        minimum height=0.5cm,
        inner sep=5.5pt
    },
        tagbox/.style={
        rectangle,
        draw=black!60,
        fill=orange!10,
        thick,
        rounded corners=1ex,
        align=center,
        minimum width=2cm,
        inner sep=5pt,
        text width=7.5cm
    },
    legendbox/.style={
        rectangle,
        draw=black!30,
        fill=gray!5,
        rounded corners=1ex,
        align=left,
        inner sep=5pt,
        text width=4.6cm
    },
    arrow/.style={
        ->,
        >=Stealth,
        thick,
        draw=black!100
    }
]

\node[tagbox] (w1) {
    \textbf{INPUT:} \\
    N;NOM;PL;DEF(importör) V;IND;ACT;PRS(vara)
};

\node[wordbox, anchor=north west,
yshift=-0.2cm] (w2) at (w1.south west) {
    \textbf{OUTPUT:}\\
    \\
    importörerna är \\
    \textit{(the importers are)}
};

\draw[arrow] (w1) -- (w2);

\node[legendbox, right=0.1cm of w2.north east, anchor=north west] (legend) {
    \scriptsize
    \textbf{LEGEND:} \\
    \textbf{N}: Noun | \textbf{V}: Verb\\
    \textbf{NOM}: Nominative | \textbf{IND}: Indicative \\
     \textbf{PL}: Plural | \textbf{ACT}: Active \\
    \textbf{DEF}: Definite | \textbf{PRS}: Present
};

\end{tikzpicture}
\caption{Illustration of the task. Based on pairs of lemmas and UniMorph-style \citep{kirov-etal-2016-large} morphological feature tags, the model's task is to generate the correct word forms.}
\label{fig:input_output}
\end{figure}

Neural networks are traditionally evaluated by randomly splitting the available data into train and test sets, with test set performance serving as a proxy for generalization ability. However, \citet{hupkes-2023-taxonomy-review-of-generalization-research} list numerous studies that have shown models achieve high scores on such test sets, at the same time failing to generalize.
They argue that transparent and systematic generalization testing should replace evaluating on random train-test splits as the status quo in NLP. In this work, we develop a dataset covering different aspects of compositional generalization to contribute to this goal, focusing on morphology. Figure~\ref{fig:input_output} illustrates the task.

Compositionality in natural language is much more complex than in the rule-based benchmarks normally used for evaluating this phenomenon \citep{dankers-etal-2022-paradox}. Natural language is characterized by a mix of productive rules, exceptions, and interacting features. Inflectional paradigms and conjugation patterns exhibit modularity and regularity, yet there are exceptions to the patterns, and correct inflection may require integrating multiple features simultaneously. We focus on Swedish, a Germanic language with fairly simple morphology, and Estonian, a morphologically rich Uralic language. Our benchmark is designed to evaluate various aspects of compositional generalization proposed by \citet{hupkes-2020-compositionality-decomposed} and \citet{keysers2020measuring}. We thus use existing methods for synthetic benchmarks as a starting point, asking to what extent they can be applied to natural language.

Another shortcoming of prior work, in addition to its focus on rule-based synthetic data, is that most existing compositional generalization datasets in languages other than English are the result of machine translation. However, \citet{wang-hershcovich-2023-evaluating-multilingual} 
show that comparing monolingual generalization performance using translated benchmarks is unfair. We therefore start from a professionally translated parallel corpus but create distinct datasets by applying language-specific processing.

Compositional generalization is challenging for today's machine learning models, but the problem could potentially be alleviated by modular models comprising specialized subparts, where solving new problems requires recombining existing components \citep{pfeiffer2023modular}.
\citet{bena2025_dynamics_of_specialization} distinguish between \emph{structural} and \emph{functional} modularity. The former refers to the architectural separation of network components
whereas the latter concerns the degree to which modules are specialized in distinct subtasks. Sparse Mixture-of-Experts models are structurally more modular than dense ones because experts can be updated independently of each other. This has the potential to reduce the risk of negative interference. In addition, sparsity pushes MoE models towards functional specialization, where experts become highly tuned for fine-grained tasks \citep{herbst2026_expertstrikesbackinterpreting}.
In this work, we ask whether that translates into improved morphological generalization and evaluate the dense and MoE variants of recent SoTA models on the proposed benchmark.

\smallskip
\noindent Our research questions are the following:
\begin{enumerate}[leftmargin=*,itemsep=0pt]
    \item To what extent can methods developed for studying compositional generalization on synthetic data be applied to natural language?
    \item What differences, if any, are there between the performance and consistency of dense and Mixture-of-Experts models when evaluating morphological compositional generalization?
\end{enumerate}

\section{Background}

\subsection{Compositional Generalization} \label{subsection_comp_gen}

Following \citet{schmidhuber1990compositional} and \citet{hupkes-2023-taxonomy-review-of-generalization-research}, we define compositional generalization as the use of previously learned components and operations to generate novel combinations of these components. Hereafter, following \citet{keysers2020measuring} and \citet{moisio-etal-2023-evaluating}, we will refer to the former as \emph{atoms} and the latter as \emph{compounds}. \citet{hupkes-2020-compositionality-decomposed} argue that the lack of consensus on whether neural networks can generalize compositionally stems from lack of agreement on what that means in practice. Therefore, 
they suggest testing the following five aspects of compositional generalization, which we also follow here:

\begin{itemize}[itemsep=1.5pt, parsep=1.5pt, topsep=1pt, leftmargin=*]
  \item \emph{Systematicity} concerns recombining known parts in novel ways.
  \item \emph{Productivity} tests length generalization.
  \item \emph{Substitutivity} evaluates robustness to synonym substitutions.
  \item \emph{Localism} examines if smaller constituents are evaluated before larger ones. 
  \item \emph{Overgeneralization} investigates how models handle exceptions.
\end{itemize}

\noindent
Furthermore, \citet{keysers2020measuring} propose \emph{distribution"-based compositionality assessment (DBCA)} to create training and test splits that are maximally suited to evaluate compositional generalization. It builds on defining the possible atoms that can make up a compound and thereafter maximizing compound divergence between the train and test set while minimizing atom divergence.

In addition, \citet{hupkes-2023-taxonomy-review-of-generalization-research} differentiate between \emph{compositional} and \emph{structural} generalization, where the former involves having to learn the meanings of atoms whereas the latter only concerns the grammatical correctness of the processed or generated text. As opposed to most existing studies on morphological generalization, we focus on compositional rather than structural generalization.


\paragraph{Existing datasets} One of the best-known datasets for evaluating compositional generalization is SCAN \citep{lake-baroni-2018-scan} that requires turning navigation commands into sequences of actions. Others include CFQ \citep{keysers2020measuring}, a semantic parsing dataset containing questions and answers, and COGS \citep{kim-linzen-2020-cogs} for evaluating models on new combinations of seen words and structures. Regarding multilingual resources, mSCAN \citep{reymond-steinert-threlkeld-2023-mscan}, Compositional Wikidata Questions (MCWQ) \citep{cui-etal-2022-compositional} and MCWQ-R \citep{wang-hershcovich-2023-evaluating-multilingual} have been introduced. 
However, all of these resources were translated from English, a strategy shown to lead to the degeneration of compositionality due to linguistic differences \citep{wang-hershcovich-2023-evaluating-multilingual}. To sidestep that issue, we start from a parallel corpus but apply a language-specific processing pipeline, leading to two distinct datasets, unconstrained by strict parallel alignment.  



\subsection{Morphological Generalization}

In morphology, the focus on English has led to the idea that there are regular patterns and exceptions but in morphologically complex languages there is often no regular form and the entire system shows variability \citep{Vihman_etal_many_ways}. For example, several of the 26 main nominal declension classes in Estonian are productive and none of them can be considered the default.
\citet{hofmann_etal_derivational} study derivation and similarly 
argue that examining generalization requires looking at cases that display variability rather than those with a lot of regularity.


The Universal Morphological Feature Schema \citep{sylak2016composition} enables defining an inflected word form in any language as a combination of its lexical meaning and features from the schema. It has been used to develop UniMorph, a large database of inflectional paradigms across many languages \citep{kirov-etal-2016-large}. The SIGMORPHON shared tasks on morphological reinflection, the task of generating inflected word forms given a lemma and a feature set, have heavily relied on UniMorph and the feature schema \citep{cotterell2016sigmorphon}. The 2022 iteration of the shared task \citep{kodner-etal-2022-sigmorphon} focused on evaluating unseen lemmas and feature combinations 
with the latter proving particularly challenging. Here we also build on the feature schema, treating morphological features as the atoms and their combinations as the compounds.


\citet{moisio-etal-2023-evaluating} identify a gap in compositional morphological generalization research using natural data. They demonstrate how the DBCA method \citep{keysers2020measuring} can be applied to a corpus of morphologically tagged natural language by treating lemmas and morphological features as the atoms and their combinations as the compounds. They propose filtering out combinations of morphological features that very often appear together with a specific lemma, and demonstrate applying this method to the training data of machine translation systems whereas in this study the focus is on the morphological generalization itself.

\paragraph{Nonce words} There is some evidence of studies overestimating the compositional generalization performance of pretrained language models due to uncontrolled lexical exposure \citep{kim_uncontrolled_lexical_exposure_2022}. Undisclosed pretraining data in LLMs has led recent studies to take inspiration from the Wug test \citep{Berko_1958_wug_test}. \citet{liu-hulden-2022-transformer-wug-test} find that Transformers fail at predicting word forms of unseen lemmas. 
\citet{weissweiler-etal-2023-counting} show that ChatGPT underperforms purpose-built systems at inflecting nonce roots. Lastly, \citet{ismayilzada-etal-2025-evaluating} discover that LLMs lack systematicity when combining affixes with nonce roots. These studies focus on structural rather than compositional generalization in the terminology of \citet{hupkes-2023-taxonomy-review-of-generalization-research} whereas our focus is on the latter.

\subsection{Specialization in MoE Models} \label{section:specialization}


Although dense models can learn specialized subnetworks, these are typically not reused or recombined; this asks for separate functions for computation and routing \citep{pfeiffer2023modular}. This means that the conditional-computation design of Mixture-of-Experts models could lead to functional modularity if different experts learn to specialize in specific subtasks. Higher-level tasks, e.g., inflecting a lemma, could then be solved by combining relevant experts via the routing mechanism, while expert separation has the potential to reduce negative interference. In fact, \citet{jacobs1991_adaptive_mixtures} argued that training a model comprising experts and a router forced to select between them leads to expert specialization. 

However, experiments with toy networks have shown that a modular architecture does not guarantee specialization \citep{mittal2022_modular_architecture_enough, bena2025_dynamics_of_specialization}. On the other hand, \citet{herbst2026_expertstrikesbackinterpreting} do find that sparsity in MoE models leads to experts specializing in fine-grained operations, for example, focusing on specific stems and affixes. Furthermore, \citet{dankers-etal-2022-paradox} find that models trained on more data are more compositional, so toy networks might not tell the entire story. This is why we evaluate SoTA language models.

A modern MoE layer replaces dense feed-forward layers with several experts and a router that activates a subset of them per input. Formally, an MoE layer consists of $N$ independent expert networks and a gating function that routes each input to a subset of the experts. The output of the MoE layer is a weighted aggregation of the selected expert outputs, $y = \sum_{i=1}^{N} g_i(x) E_i(x)$, where $E_i(x)$ is the output of expert $i$ for input $x$ and $g_i(x)$ the gating weight for that expert and input.



\section{Method}

\subsection{Languages}

\paragraph{Estonian} is a Uralic language with rich morphology. Nouns, adjectives, numerals and pronouns are inflected for number and case. There are 14 cases and 26 main declension classes. Verbs in Estonian have finite and non-finite forms. The former are inflected for mood, tense, voice, aspect, person, and number. Verbs are categorized into 12 main declension classes. \citet{ehala2009_estonian_morphology} concludes that Estonian verbal morphology is agglutinative whereas nominal morphology exhibits fusional traits.

\paragraph{Swedish} is a Germanic language closely related to English; however, while not as complex as Estonian, it has a richer morphological system than English. Swedish nouns are inflected for number, definiteness, and case and belong to one of two possible genders. There are four declension classes. Swedish verbs are inflected for tense and mood. There are four different verb paradigms.

\begin{table}
\small
\begin{center}
\begin{tabular}{lcccc}
 \toprule
 & \multicolumn{2}{c}{Atoms} & \multicolumn{2}{c}{Compounds}\\
 \cmidrule(r){2-3} \cmidrule(l){4-5}
 Language & unique & all & unique & all\\
 \midrule
 Estonian & 36 & 351\,868 & 96 & \hphantom{0}98\,657 \\
 Swedish & 23 & 344\,304 & 27 & \hphantom{0}86\,643 \\ 
 \bottomrule
\end{tabular}
\caption{The number of atoms (features) and compounds (feature combinations) in the dataset.}
\label{table:count}
\end{center}
\end{table}

\subsection{Corpus}

\textbf{DGT-TM} \citep{steinberger-etal-2012-dgt} is a translation memory covering all treaties, regulations and directives of the European Union. To date, it has been translated into all official languages of the EU and new data is released annually. We extracted parallel data for Estonian and Swedish from the 2024 release\footnote{\url{https://data.europa.eu/data/datasets/dgt-translation-memory}} by first extracting parallel pairs for each language and English, removing duplicates, and thereafter combining those to get aligned texts in Estonian and Swedish. We used 10 000 randomly sampled parallel items for the experiments.


\subsection{Data Processing}\label{section: data_processing}

\begin{figure*}[t!]
\centering
\scriptsize
\def\figw{15.5cm}
\def\gap{0.3cm}
\pgfmathsetlengthmacro\wfour{(\figw-3*\gap)/4-6pt}
\pgfmathsetlengthmacro\rowtwo{\figw-2*\gap-18pt}
\pgfmathsetlengthmacro\wloc{0.29*\rowtwo}%
\pgfmathsetlengthmacro\wsub{0.33*\rowtwo}%
\pgfmathsetlengthmacro\wover{0.38*\rowtwo}%
\def\tok#1#2{\mbox{\textcolor{blue!70!black}{#1}(#2)}\hspace{0.5em plus 0.2em}}%
\def\note#1{{\color{black!55}\itshape #1}}%
\def\tag#1{{\color{black!60}#1}}%
\begin{tikzpicture}[
    testbox/.style={
        rectangle, draw=black!35, fill=blue!3, semithick,
        rounded corners=0.8ex, align=center, anchor=north west,
        inner xsep=3pt, inner ysep=5pt,
        font=\scriptsize\linespread{1.15}\selectfont
    },
    col4/.style={testbox, text width=\wfour, minimum height=1.95cm},
    row2/.style={testbox, minimum height=2.25cm},
    arrow/.style={->, >=Stealth, semithick, draw=black!45, rounded corners=3pt},
]

\node[draw=black!35, fill=gray!6, rounded corners=4pt, inner sep=4pt,
      anchor=north west, font=\scriptsize] (dataset) at (0,0) {%
    \renewcommand{\arraystretch}{1.25}%
    \arrayrulecolor{black!15}%
    \begin{tabularx}{\dimexpr\figw-8pt\relax}{@{}l>{\raggedright\arraybackslash}X r@{}}
        \textbf{S1} & \tok{ADJ;CMPR;IN+ABL;SG}{suur}\tok{N;IN+ABL;SG}{tulemus}\tok{N;NOM;SG}{karbamiidisisaldus}\tok{V;ACT;PRS;POS;IND;3;SG}{olema} & \textit{(4)} \\ \hline
        \textbf{S2} & \tok{N;NOM;PL}{tehing}\tok{V;PASS;PRS;POS;IND}{jätma}\tok{N;IN+ABL;PL}{andmed} & \textit{(4)} \\ \hline
        \textbf{S3} & \tok{V;ACT;PRS;POS;COND;3;SG}{tulema}\tok{N;AT+ESS;PL}{üksikisik}\tok{N;IN+ALL;SG}{poliitreklaam}\tok{ADJ;SPRL;AT+ESS;SG}{hea}\tok{N;AT+ESS;SG}{mood} & \textit{(8)} \\ \hline
        \textbf{S4} & \tok{N;TRANS;SG}{lisa}\tok{N;NOM;PL}{omadus}\tok{N;FRML;SG}{söödalisand}\tok{N;GEN;PL}{savimineraal}\tok{N;AT+ALL;PL}{omadus} & \textit{(8)} \\ \hline
        \textbf{S5} & \tok{N;IN+ESS;SG}{paragrahv}\tok{N;PRT;PL}{jõustumiskuupäev}\tok{V.PTCP;PASS;PST}{võtma}\tok{ADJ;CMPR;GEN;SG}{selge}\tok{N;COM;SG}{sõnastus} & \textit{(12)} \\ \hline
        \textbf{S6} & \tok{N;IN+ESS;SG}{hulk}\tok{V;PASS;PST;POS;IND}{leidma}\tok{N;GEN;PL}{kulu}\tok{V;ACT;PST;POS;IND;3;SG}{tegema}\tok{N;AT+ALL;SG}{biodiislikütus}\tok{N;AT+ESS;SG}{kehtestamine}\tok{N;COM;SG}{õigus} & \textit{(13)} \\ \hline
        \textbf{S7} & \tok{N;GEN;SG}{krüptovara}\tok{N;PRT;SG}{emiteerimine}\tok{N;FRML;SG}{vara}\tok{N;IN+ESS;PL}{seeria}\tok{V;ACT;PRS;POS;COND;3;SG}{tulema} & \textit{(11)} \\ \hline
        \textbf{S8} & \tok{N;NOM;SG}{piirkond}\tok{V;ACT;PRS;POS;IND;3;SG}{piirnema}\tok{N;COM;SG}{mander}\tok{N;IN+ALL;SG}{tsoon}\tok{ADJ;SPRL;PRT;SG}{läänepoolne} & \textit{(13)} \\
    \end{tabularx}};

\node[anchor=north west, inner sep=0pt, font=\footnotesize\bfseries\color{black!55}]
    (splits) at ([yshift=-0.3cm]dataset.south west) {TEST SPLITS};
\draw[black!20] ([xshift=5pt]splits.east) -- (splits.east -| dataset.east);

\node[col4] (t1) at ([yshift=-0.25cm]splits.south -| dataset.west) {%
    \textbf{Random}\\[2pt] \texttt{S7 S8}};
\node[col4] (t2) at ([xshift=\gap]t1.north east) {%
    \textbf{DBCA}\\ \note{min(atom divergence)}\\ \note{max(compound divergence)}\\[2pt] \texttt{S1 S6}};
\node[col4] (t3) at ([xshift=\gap]t2.north east) {%
    \textbf{Systematicity}\\ \tag{\gtick\,N;IN+ABL;PL}\\ \tag{\gtick\,ADJ;SPRL;PRT;SG}\\ \tag{\gtick\,V;PASS;PRS;POS;IND}\\[2pt] \texttt{S2 S8}};
\node[col4] (t4) at ([xshift=\gap]t3.north east) {%
    \textbf{Productivity}\\ \note{>12 items}\\[2pt] \texttt{S6 S8}};

\node[row2, text width=\wloc] (t5) at ([yshift=-0.6cm]t1.south west) {%
    \textbf{Localism}\\[1pt]
    \begin{tabular}{@{}l@{}}
        S7.1\ N;GEN;SG(krüptovara)\\
        S7.2\ N;PRT;SG(emiteerimine)\\
        S7.3\ N;FRML;SG(vara)\\
        \dots
    \end{tabular}};
\node[row2, text width=\wsub] (t6) at ([xshift=\gap]t5.north east) {%
    \textbf{Substitutivity}\\[1pt]
    \begin{tabular}{@{}r@{\ \ }l@{}}
        \note{orig.} & N;GEN;SG(krüptovara)\\
        \note{syn.}  & N;ENAF;TEK(krüptovara)\\[3pt]
        \note{orig.} & N;NOM;SG(piirkond)\\
        \note{syn.}  & N;NOM;TEK(piirkond)
    \end{tabular}};
\node[row2, text width=\wover] (t7) at ([xshift=\gap]t6.north east) {%
    \textbf{Overgeneralization}\\[1pt]
    N;FRML;SG(vara)\\
    $\neq$ vara\textbf{na}\quad $=$ vara\textbf{ks}\\[3pt]
    V;ACT;PRS;POS;IND;3;SG(piirnema)\\
    $\neq$ piirne\textbf{b}\quad $=$ piirne\textbf{vad}};

\coordinate (bus) at ($(t1.south)!0.5!(t5.north -| t1.south)$);
\draw[semithick, draw=black!45] (t1.south) -- (bus);
\foreach \t in {t5,t6,t7} \draw[arrow] (bus) -| (\t.north);
\end{tikzpicture}
\caption{Excerpts from 8 Estonian samples (original lengths in parentheses). Below: an illustration of the various test splits. The train sets for the splits in the first row consist of the remaining samples. The localism split does not have a separate train set. The remaining two train sets are modified versions of the random train set (Section~\ref{section: data_splits}).}
\label{fig:example}
\end{figure*}
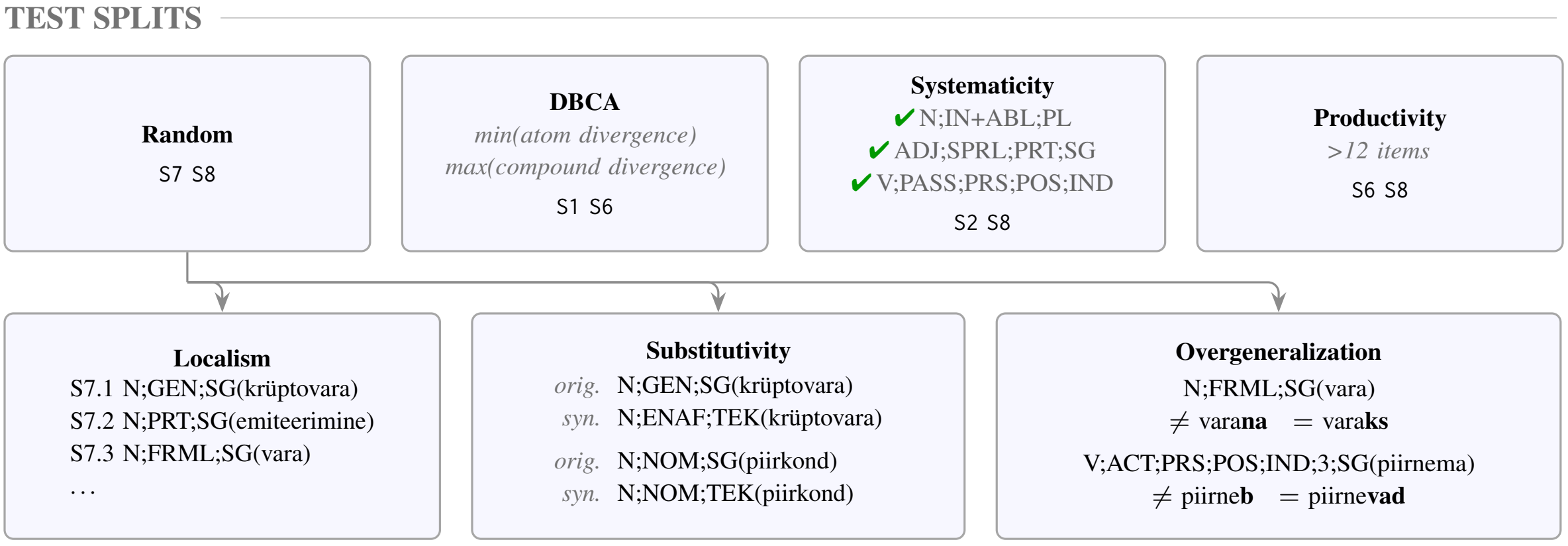

We convert text samples into UniMorph-style feature-lemma combinations by replacing the forms of inflectable words by the combination of their morphological features and the lemma. The top part of Figure \ref{fig:example} shows what the data looks like after the preprocessing step.





\textbf{Estonian} data was tagged using EstNLTK \citep{estnltk} and disambiguated with GliLem \citep{dorkin2025_glilem_estonian}. We disabled guessing the forms of unknown words in EstNLTK. Nouns, verbs and adjectives were included in the dataset. The positive lemmas of comparative and superlative adjectives were extracted from the  Ekilex API \citep{ekilex}. The conversion table from Eesthetic \citep{beniamine-etal-2024-eesthetic} was used to convert EstNLTK's morphological tags into UniMorph features. EstNLTK was also used to synthesize all possible inflected forms given a lemma and morphological tags.


\textbf{Swedish} data was tagged using Sparv \citep{hammarstedt-etal-2025-sparv-354181}, keeping nouns, verbs, participles and adjectives. The Universal Dependencies \citep{nivre-etal-2017-universal} features from Sparv were converted into UniMorph features following \citet{mccarthy2018_ud_to_unimorph}. SALDO \citep{saldo} was used to extract all possible inflected forms given a lemma and morphological tags.


We only kept words for which both the lemma and UniMorph features could be extracted. After data processing, removing duplicates and filtering out feature combinations with a weight under 0.25 (following \citet{moisio-etal-2023-evaluating} but setting a slightly lower threshold), there are 9306 samples in Estonian and 9172 in Swedish. 
We deviate from \citet{moisio-etal-2023-evaluating}, who define both lemmas and morphological features as atoms, by only defining the features as atoms and their combinations as compounds. 
This reflects a difference in focus: they study structural generalization whereas we study compositional generalization. Therefore, our data explicitly uses morphological features as symbols rather than natural language text. We treat lemmas as variables and ask whether models learn the meanings of the features, which resembles \citet{hupkes-2020-compositionality-decomposed}, who study whether models learn the meanings of string edit operations applicable to arbitrary string sequences. 
Table~\ref{table:count} shows the number of atoms and compounds in our data.

\subsection{Data Splits} \label{section: data_splits}

Below we describe the constructed data splits\footnote{The data splits are available on \href{https://huggingface.co/datasets/liu-nlp/morphological_compositional_generalization}{Hugging Face}. The code is available \href{https://github.com/liu-nlp/morphological_compositional_generalization}{here}.}, which are also illustrated in Figure~\ref{fig:example}. The DBCA split is based on \citet{keysers2020measuring, moisio-etal-2023-evaluating} and the last five splits follow \citet{hupkes-2020-compositionality-decomposed}. The overgeneralization split involves synthetic rules but all other splits fall in the natural language domain. Appendix \ref{appendix: data_splits} shows the number of train and test samples per split.

\paragraph{Random baseline} tests how well models perform when the train and test sets are drawn from the same distribution. We split the data randomly into a train and a test set containing 70\% and 30\% of the samples. The test set is further randomly divided into two equally sized sets, each of which is in turn used as a validation and a test set. This cross-validation-like setup is used with all data splits after randomly splitting the test set. The data splits for substitutivity, localism and overgeneralization use the random train-test splits as their starting point.

\paragraph{DBCA split} controls the distribution of feature combinations between train and test. It treats morphological features as atoms and their combinations as compounds, creating splits where the compound distribution in the test set diverges from training. This tests whether models can handle seen features in unfamiliar combinations. We set the ratio of test items to be between 25 and 35\%. While \citet{keysers2020measuring} report compound divergences close to 70\% on their proposed CFQ, in this study they are much smaller, slightly over 2\% for Swedish and under 4\% for Estonian. The atom divergences for both languages are close to 1\%. For the random split both divergences are close to zero.

\paragraph{Systematicity split} tests whether models can handle new combinations of previously seen atoms and thus builds on the same idea as DBCA. However, DBCA with the threshold values used by \citet{keysers2020measuring, moisio-etal-2023-evaluating} prioritizes having all atoms represented in the training set whereas for the systematicity split, we select three compounds per language and assign all samples containing one or more of these to the test set. For Estonian, these are present passive indicative verbs, plural nouns in the elative case and superlative adjectives in the partitive case. For Swedish, past passive indicative verbs, genitive forms of plural definite nouns as well as indefinite singular forms of adjectives with the common gender are chosen. The remaining samples belong to the train set. This gives a compound divergence around 8-9\% for both Estonian and Swedish. All the atoms are however present in the train set and the atom divergences are therefore below 1\%.

\paragraph{Productivity split} tests whether models can generalize to compound sequences that are longer than the ones they were trained on. We assign sequences longer than 12 compound--lemma combinations to the test set and all others to the train set.




\paragraph{Substitutivity split} tests whether models learn abstract roles for features rather than relying on specific label identity. Being interested in whether models treat the original and the synonymous feature consistently at test time, we focus on evaluating consistency, as suggested by \citet{hupkes-2020-compositionality-decomposed}. We create the train set by replacing half of the occurrences of selected atoms in the random train split with a made-up synonym based on the name of the feature in another language. We use ENAF for genitive (GEN), PAH for comparative (CMPR), EDLG for passive (PASS) and TEK for singular (SG). There are two test sets: one using the original features and a copy of it that instead uses the synonymous features.


\paragraph{Localism split} examines whether model predictions are consistent when predicting the entire output sequence at once compared to having to predict the output sequence one isolated compound-lemma pair at a time. This tests to what extent model predictions are local or global. Here we also evaluate consistency. Following \citet{hupkes-2020-compositionality-decomposed} and to investigate how the same model performs in these two different scenarios, we use the model trained on the random train set for evaluating localism.


\paragraph{Overgeneralization split} tests to what extent models apply rules based on the remaining data to exceptional forms. An example in English would be adding the suffix \textit{-ed} to the word \textit{go} to form its past tense. In this study, we create synthetic exceptions by assigning selected atoms new meanings in specific contexts. In Estonian, the output word should be 1) in plural instead of singular if the latter feature co-occurs with the features for verb, indicative and present; 2) in the translative case if the essive case feature co-occurs with the features for noun and singular. The first exception is applied 3811 times in the train set and appears 756 and 759 times in the test splits. The latter is applied 233 times in the train set and 35 and 43 times in the test sets. In Swedish, the output word should be 1) in plural instead of singular if the latter feature co-occurs with the features for noun, genitive and indefinite; 2) in the passive instead of active voice if the active feature co-occurs with the features for verb and infinitive. The first exception is applied 249 times in the train set and 58 and 59 times in the test sets. The second is applied 3762 times in the train set and 861 and 790 times in the test sets.

\paragraph{Prior exposure} Because it has been shown that experiments testing the compositional generalization ability of pretrained language models tend to overestimate their performance \citep{kim_uncontrolled_lexical_exposure_2022}, we also run experiments aiming to minimize the chance of previous exposure to similar examples. Firstly, hypothesizing that SoTA LLMs are familiar with UniMorph features, we create duplicates of all data splits, replacing each UniMorph feature with a 2--4-letter codename. 
The differences in results are minor (Figure \ref{fig:codenames}, Appendix \ref{appendix: supplementary_results}). Secondly, we generate and validate 50 Estonian nonce nouns (see Appendix \ref{appendix: nonce_words} for details). Thereafter, we extract the 50 most frequently occurring nouns in the random train split and replace them with the generated nonce words in the two random test splits. We discuss the results of this experiment in \ref{section: error_analysis}.

\subsection{Models}

It is not obvious which dense and Mixture-of-Experts models to evaluate for a fair comparison. Matching the total parameter count means that the dense model uses significantly more compute per example whereas matching the active parameter count instead means that the MoE model has a larger capacity. There is thus no perfect alternative and therefore we consider a variety of options.

We evaluate the base models of three recent massively multilingual model families: Qwen 3 \citep{qwen3technicalreport_2025}, Qwen 3.5 \citep{qwen3.5_2026} and Gemma 4 \citep{gemma4_2026}. The MoE models have 30B, 35B and 26B parameters in total, respectively, with 3B active parameters for the first two and 4B for Gemma 4. All three activate 8 experts per input, in addition, Qwen 3.5 and Gemma 4 activate a shared expert. We include the dense variants of the following parameter counts: 1.7B, 4B, 8B and 14B -- which performs on par with the MoE model \citep{qwen3technicalreport_2025} -- for Qwen 3; 2B, 4B and 9B for Qwen 3.5; and 31B for Gemma 4. Both Qwen 3 and Qwen 3.5 support Estonian and Swedish. While the list of supported languages is unavailable for Gemma 4, it includes over 140 languages, making it highly likely that both our target languages are supported. All these models are open-source under the Apache 2.0 license.

Due to resource constraints and based on the finding that LoRA \citep{hu2021_lora} performs similarly to full fine-tuning as long as not capacity constrained \citep{schulman2025_lora}, we train LoRA adapters using the train set of each data split described above (except for localism). We train two LoRA adapters on each train set, using each of the two test splits as the validation split in turn. Results are reported on the other test set. Details on adapter training are in Appendix \ref{appendix: hyperparam}.

\begin{figure*}
    \small
    \centering
    \includegraphics[width=0.6\textwidth]{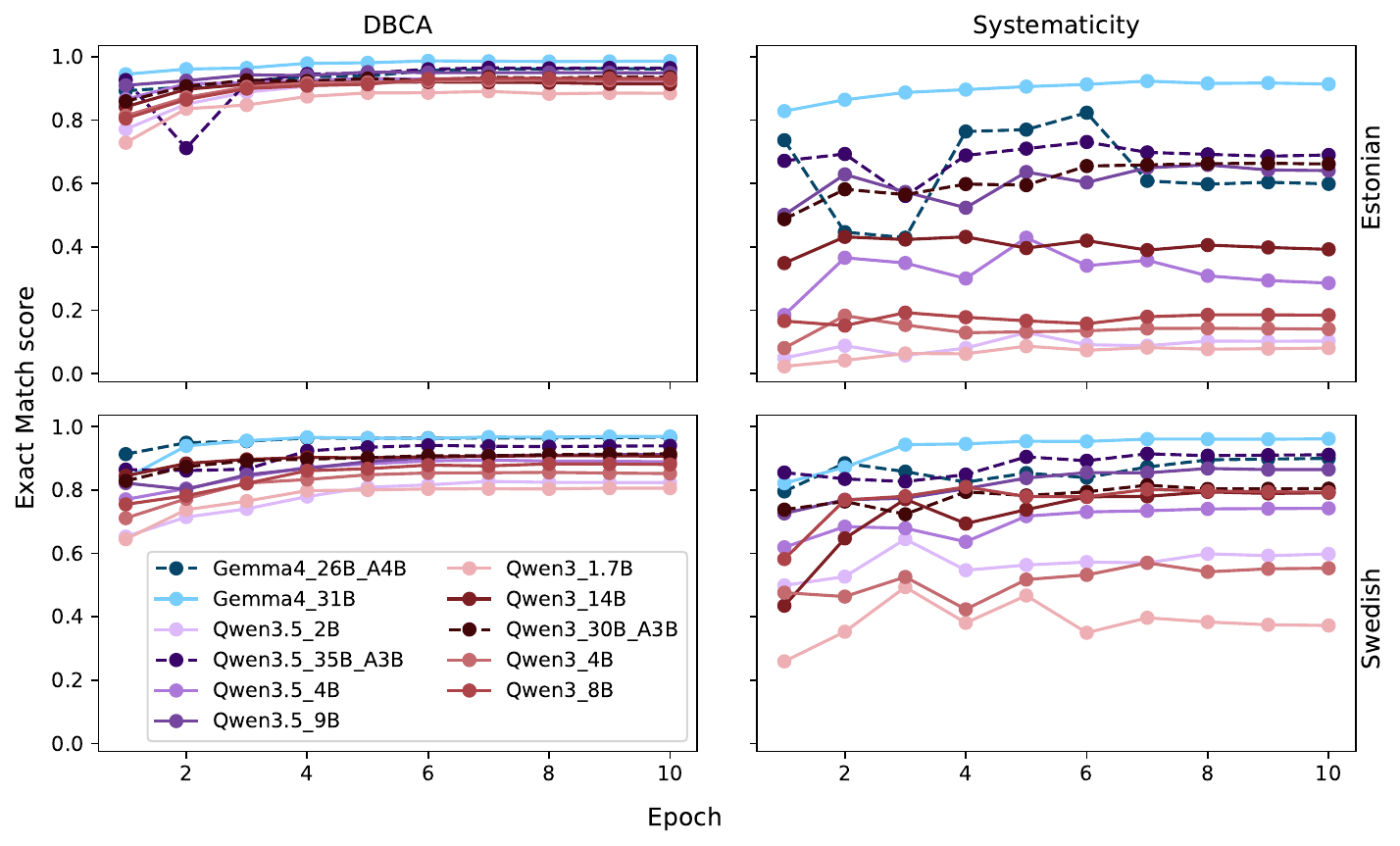}
    \caption{\label{fig:DBCA_syst}Comparison between the DBCA and systematicity splits.}
\end{figure*}

\subsection{Evaluation}

We evaluate exact match, i.e., if each generated word in the output corresponds to a possible inflection given by the lemma and morphological tags. We average the results on the two test sets, using the checkpoint with the lowest validation loss when not reporting scores over time. For substitutivity, we also evaluate the consistency of lemmas whose feature set includes one of the synonymous features. For the localism split, we compare entire sequences generated all at once or for each word in isolation. For overgeneralization, we also look at how many output words match the rule-based word form or the exception. Generations with a different number of words than compound-lemma pairs in the input are counted as mismatches when calculating exact match and are not analyzed for consistency or exceptions.





\section{Results and Discussion}


\begin{figure*}
    \small
    \centering
    \includegraphics[width=0.6\textwidth]{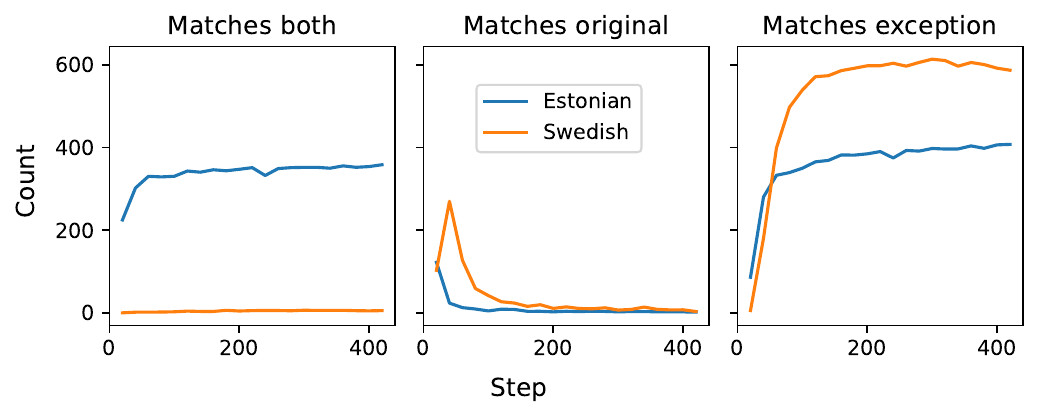}
    \caption{\label{fig:exceptions_matches} Number of generations that match either the rule-based word form, the exception or both.}
\end{figure*}

\subsection{Synthetic Data vs.\ Natural Language}\label{section: synth_vs_natural}

Our first research question asks how well methods developed for synthetic compositionality benchmarks transfer to natural language. We find that they transfer only partially: the methods are applicable in principle, but with weaker control over the train--test distribution and noisier results.

\paragraph{Controlling compound divergence (DBCA and systematicity)}
Both splits aimed to control for the distribution of atoms and compounds appearing in the train and test sets. Figure \ref{fig:DBCA_syst} shows the average exact match scores per model and epoch. All models perform worse on the systematicity split compared to the DBCA split and the differences between models are larger. This is consistent with the higher compound divergence of the systematicity split as discussed in Section~\ref{section: data_splits}. Although \citet{keysers2020measuring} proposed DBCA as a method applied to a realistic dataset, they also chose the data generation rules to only include a few meaningful atoms. This is not possible with a natural language corpus and thus we do not see compound divergences anywhere close to their 70\%. Although we considered defining both morphological features and lemmas as atoms, the compound divergences when doing that were still below 30\%.

\paragraph{Length generalization (productivity)}
Our productivity split differs from its synthetic counterpart introduced by \citet{hupkes-2020-compositionality-decomposed} where the separation into a train and a test set is based on the number of string edit operations in the input. In our case, that would correspond to splitting the data based on the number of morphological features. However, while the string edit operations such as \textit{copy} or \textit{repeat} can be arbitrarily combined, this is not the case with morphological features where splitting by compound length results in some features being absent from the training set. Therefore, we defined the length as the number of compound--lemma pairs in the input. There is a slight downward trend for all models the longer the test sequences get (Figure \ref{fig:productivity}, Appendix \ref{appendix: supplementary_results}). While \citet{csordas-etal-2021-devil} showed that the relative positional embeddings used in LLMs lead to perfect length generalization on SCAN \citep{lake-baroni-2018-scan}, these results suggest that length generalization is still a challenge.

\paragraph{Handling exceptions (overgeneralization)}
The overgeneralization split revealed another difference between studying compositional generalization using a rule-based benchmark and natural language, namely, that the latter is significantly noisier. Like \citet{hupkes-2020-compositionality-decomposed}, we also find that models learn exceptions early during training as can be seen in the two rightmost columns of Figure \ref{fig:exceptions_matches} that averages over all models and test sets, evaluated every 20 steps during the first epoch. However, the leftmost column shows a large number of the relevant words in Estonian matching both forms. A closer look revealed that this is caused by the verb \textit{to be}, which, unlike other Estonian verbs, is the same in third person singular and plural in the present tense.

\paragraph{Error analysis}\label{section: error_analysis}
On the original random baseline, all models perform well, with exact match scores of 68--91\% on Estonian and 83--95\% on Swedish (see Table~\ref{table:baseline_scores}); the Gemma 4 MoE model performs best on both languages. For each model, we randomly sample 100 mismatches between the expected and generated word form, and find the two most common error categories to be generating a different form of the correct lemma or an ungrammatical word (see Table~\ref{table:error_analysis} in Appendix~\ref{appendix: supplementary_results} for a detailed overview). 

Interestingly, many of the errors are cases of overgeneralization where common patterns are applied to words that follow different patterns. A frequent error in Estonian is adding the correct ending to the nominative rather than the genitive word form that most Estonian cases are actually formed from. Examples include \textit{ankur+d} instead of the correct \textit{ankru+d} as the plural nominative of \textit{anchor} and \textit{vesi+ga} instead of \textit{vee+ga} as the comitative of \textit{water}. Similarly, while many Swedish words in the plural nominative end in \textit{-er}, the words \textit{package} and \textit{institute} do not, instead being identical to the lemmas \textit{paket} and \textit{institut}. In some cases it is unclear whether a generation is a case of overgeneralization. For example, \textit{extrakten} could either be a plural definite form of the noun \textit{extract} or an overgeneralization of a pattern that applies to words with the common gender, adding the suffix \textit{-en} to form the singular definite form of \textit{extrakt}.

Compared to rule-based benchmarks, studying compositional generalization on natural language reveals that learning the meanings of individual morphological features is not enough for reliable generalization, as rule application varies by declension class, showing the importance of studying generalization in settings that involve variability.

To continue, Table~\ref{table:baseline_scores} shows that compared to the original test splits, the scores are considerably lower on the Estonian test splits containing nonce words, with exact match scores between 43 and 63\%. This points toward the results on the original test splits  likely being an upper bound due to prior exposure to the lemmas in our data as discussed in \ref{section: data_splits}. Furthermore, evaluation on the test splits containing nonce words and our subsequent error analysis revealed that in addition to making errors of the types discussed above, the LLMs in our study also exhibit what \citet{weissweiler-etal-2023-counting} call a real word bias, occasionally generating a word form of a real lemma that is similar to the nonce lemma in the input.

\begin{table}
\small
\footnotesize
\begin{center}
\begin{tabular}{ >{\centering\arraybackslash}p{0.4cm} >{\centering\arraybackslash}p{2.5cm} >{\centering\arraybackslash}p{0.8cm} >{\centering\arraybackslash}p{0.8cm} >
{\centering\arraybackslash}p{0.8cm}}
 \toprule
 Type & Model & Estonian & Estonian (nonce) & Swedish \\
 \midrule
\multirow{3}{*}{MoE} & Gemma4-26B-A4B & 0.91 & 0.61 & 0.95 \\
                   & Qwen3-30B-A3B & 0.81 & 0.57 & 0.90 \\
                   & Qwen3.5-35B-A3B & 0.88 & 0.58 & 0.87 \\
 \midrule[\heavyrulewidth]
 \multirow{8}{*}{Dense} & Gemma4-31B & 0.82 & 0.53 & 0.91 \\
                        & Qwen3-1.7B & 0.68 & 0.43 & 0.83 \\
                        & Qwen3-4B & 0.76 & 0.54 & 0.89 \\
                        & Qwen3-8B & 0.80 & 0.56 & 0.90 \\
                        & Qwen3-14B & 0.81 & 0.54 & 0.92 \\
                        & Qwen3.5-2B & 0.72 & 0.43 & 0.87 \\
                        & Qwen3.5-4B & 0.82 & 0.57 & 0.90 \\
                        & Qwen3.5-9B & 0.84 & 0.63 & 0.89 \\
 \bottomrule
\end{tabular}
\caption{Exact Match score on the random baseline reported on the checkpoint with the lowest validation loss, averaged across the two test sets.}
\label{table:baseline_scores}
\end{center}
\end{table}



\subsection{Evaluating Consistency}

\begin{figure}
    \small
    \centering
    \includegraphics[width=0.5\textwidth]{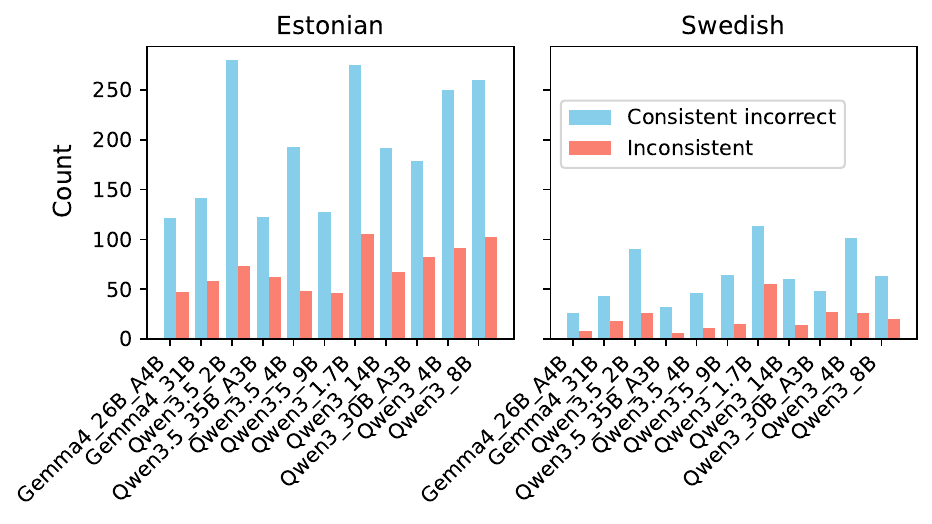}
    \caption{\label{fig:sub_consistency}Number of consistent incorrect vs inconsistent generations in the substitutivity split.}
\end{figure}

The substitutivity and localism splits aimed to investigate whether models treat features consistently, rather than merely correctly. On the substitutivity split, the exact match scores are very similar for the test sets using the original and the synonymous features (Figure \ref{fig:sub} in Appendix \ref{appendix: supplementary_results}). However, we were most interested in the consistency of words whose feature set included one of the relevant features. Figure \ref{fig:sub_consistency} shows the average number of such words where the generations in the two cases were either inconsistent or consistent but incorrect. The number of correct consistent cases is omitted because they make up an overwhelming majority of all cases. Contrary to \citet{hupkes-2020-compositionality-decomposed}, we find that incorrect but consistent examples outnumber inconsistent generations. This might be due to language-related biases acquired during pretraining, leading to consistency even in the case of incorrect predictions. The localism split shows a different pattern. Although the correct consistent examples again make up the majority, inconsistent generations outnumber incorrect but consistent generations (Figure \ref{fig:localism} in Appendix \ref{appendix: supplementary_results}). These results suggest that surrounding context drives consistency in the substitutivity setting, but when forced to generate words in isolation, models are inconsistent when wrong.

\subsection{Comparing MoE and Dense Models}

Our second research question asks whether MoE  models show improved morphological compositional generalization compared to dense ones. 

None of the data splits in our study revealed systematic differences between the abilities of dense and Mixture-of-Experts models to morphologically compositionally generalize. The results are consistent across the board: all models display lower exact match scores on the systematicity split compared to the random baseline and the DBCA splits; show a downward trend on the productivity split; learn exceptions early during training; and demonstrate a larger number of incorrect but consistent examples than inconsistent ones in the substitutivity split, at the same time showing the opposite pattern for the localism split. This is consistent with the experiments discussed in \ref{section:specialization} arguing that structural modularity does not guarantee functional specialization but at the same time contradicts the findings of \citet{herbst2026_expertstrikesbackinterpreting} who discover fine-grained linguistic experts in recent MoE models. A plausible explanation could be the limited amount of Estonian and Swedish these models have seen or that they suffer from \textit{the curse of multilinguality} \citep{conneau-etal-2020-unsupervised}, which might prevent such fine-grained experts from appearing. It is also possible that we used a suboptimal number of experts for the task during inference \citep{zhao2026_sparse}.


\section{Conclusion}

We propose a benchmark for evaluating morphological compositional generalization in Estonian and Swedish, treating morphological features as atoms and their combinations as compounds. We use it to answer two questions. First, we ask to what extent methods developed for rule-based compositionality benchmarks can be applied to natural language, finding several cases where they are either less effective or cannot be applied. We also find that learning the meanings of individual morphological features is not enough for reliable generalization because their application is determined by the declension class. Second, we ask whether Mixture-of-Experts models show improved morphological compositional generalization compared to their dense counterparts.
We evaluate three recent model families, finding no systematic differences between the two, suggesting that structural modularity alone does not imply improved morphological generalization. Whether this is a consequence of the massively multilingual nature of the evaluated models, and whether other mechanisms believed to promote functional modularity such as resource constraints lead to improved generalization, remains a question for future work.



\section*{Limitations}

This study has several limitations. Firstly, our conclusions are based on experiments with two languages and might therefore not generalize. In addition, our error analysis revealed that parsing errors have been introduced during the data processing stage, which might affect the results. Furthermore, the Estonian nonce words were generated and validated by a single annotator, which means that the results on the data splits containing nonce words should be taken with a grain of salt.

To continue, a fundamental challenge for comparing dense and Mixture-of-Experts models is that it is not clear how to match these two architecture variants so that the comparison is fair. The intention of studying multilingual state-of-the-art models further limited the number of available alternatives. Also, we assume that all models in a single family used the same pretraining data. While reported to be true for Qwen 3 \citep{qwen3technicalreport_2025}, this is unconfirmed for Qwen 3.5 and Gemma 4. Lastly, although we use a cross-validation-like setup, due to computational resources, we limit ourselves to two test sets per data split.

\section*{Acknowledgments}

We thank the anonymous reviewers for their constructive feedback and insightful suggestions. We also thank Eleri Aedmaa and the Institute of the Estonian Language for help with preprocessing comparative and superlative Estonian adjectives. This work was supported by the Wallenberg AI, Autonomous Systems and Software Program (WASP) funded by the Knut and Alice Wallenberg Foundation. The computations were enabled by the Berzelius resource provided by the Knut and Alice Wallenberg Foundation at the National Supercomputer Centre and by the National Academic Infrastructure for Supercomputing in Sweden (NAISS), partially funded by the Swedish Research Council through grant agreement no. 2022-06725.

\bibliography{custom}

\appendix

\section{Data Splits}\label{appendix: data_splits}

\begin{table}[H]
\begin{center}
\begin{tabular}{ lcc } 
 \toprule
 Split & Train & Test \\
 \midrule
 Random & 6515 & 1396 + 1395 \\ 
 DBCA & 6844 & 1231 + 1231 \\
 Systematicity& 7303 & 1002 + 1001 \\
 Productivity & 6215 & 1546 + 1545  \\
 Substitutivity & 6515 & 2 x (1396 + 1395) \\
 Localism & - & 1396 + 1395 \\
 Overgeneralization & 6515 & 1396 + 1395 \\
 \bottomrule
\end{tabular}
a)

\vspace{0.5cm}
\begin{tabular}{ lcc } 
\toprule
 Random & 6421 & 1376 + 1375  \\ 
 DBCA & 5975 & 1599 + 1598  \\
 Systematicity & 6993 & 1090 + 1089  \\
 Productivity & 6647 & 1263 + 1262  \\
 Substitutivity & 6421 & 2 x (1376 + 1375)  \\
 Localism & - & 1376 + 1375  \\
 Overgeneralization & 6421 & 1376 + 1375  \\
 \bottomrule
\end{tabular}
b)
\caption{Number of samples in all Estonian (a) and Swedish (b) data splits.}
\end{center}
\end{table}

\section{Training Details}\label{appendix: hyperparam}

\begin{table}[H]
\centering
\begin{tabular}{cc} 
 \toprule
 Hyperparameter & Possible values \\
 \midrule
 Rank & 16, 32, 64, 128 \\
 Alpha & 1x or 2x rank \\
 Learning rate & 1e-5 to 5e-4 \\
 Weight decay & 0.01 to 0.1 \\
 LoRA dropout & 0 to 0.1 \\
 \bottomrule
\end{tabular}
\caption{Values included in the hyperparameter search.}
\label{tab:hyperparams}
\end{table}

We train the models using the \textit{transformers}, \textit{trl} and \textit{peft} libraries.
We apply LoRA to both self-attention and feed-forward layers, including both shared and non-shared experts. We do not apply LoRA to the router in MoE models due to known instabilities (and an experiment on Qwen 3.5 MoE showed that the patterns remained the same), as well as to the linear attention layers in Qwen 3.5 because of its focus on long sequence lengths. All data samples in our dataset are shorter than 2048 tokens. For each LoRA adapter, we run a hyperparameter search to find the best rank, alpha, learning rate, weight decay and LoRA dropout. Table~\ref{tab:hyperparams} shows the various hyperparameter values we search among.

For the MoE models, we set LoRA dropout to 0 as fine-tuning the experts requires specifying target parameters alongside target modules and the \textit{peft} library does not support the combination of LoRA dropout and target parameters. We run 5 hyperparameter searches with a length of 1 epoch and thereafter use the hyperparameters that lead to the lowest validation loss for the final training run. For the substitutivity split, the validation loss is the average of the original test split and the one where features have been replaced by synonyms. We train all LoRA adapters for 10 epochs with an effective batch size of 16. We used Nvidia A100 GPUs for training the dense Qwen 3 and Qwen 3.5 models and Nvidia H200 GPUs for training the remaining models. The total training cost was 1254 hours on A100 40GB GPUs, 2467 hours on A100 80GB GPUs and 2570 hours on H200 GPUs.

\section{Nonce Word Generation}\label{appendix: nonce_words}

For generating nonce nouns in Estonian, we used the lexicon from Vabamorf, a rule-based morphological analyzer for Estonian \citep{kaalep2001_vabamorf} to get a list of nouns. Thereafter, we extracted the inflectional paradigm for each noun from the Ekilex API \citep{ekilex} and grouped nouns together based on length, inflectional paradigm and inflectional pattern. We filtered out all lemmas shorter than 4 characters, after which we applied UniPseudo \citep{new_2024_unipseudo} to nouns in each group to generate a list of potential nonce nouns. Lastly, we checked the generated nonce words against EstNLTK \citep{estnltk}, only keeping the ones that the library did not recognize. That gave us 2943 Estonian nonce nouns. Thereafter, the first author randomly sampled nonce words from that list and annotated these with their singular and plural forms in all 14 Estonian cases, filtering out any word whose annotated inflection pattern did not match the one of the group it was initially generated from. For the experiments in this study, we used 50 Estonian nonce nouns validated using this method.



\onecolumn

\section{Supplementary Results}\label{appendix: supplementary_results}
\suppressfloats[t]

\begin{table*}[!h] 
\small
\begin{center}
a) \begin{tabular}{ >{\centering\arraybackslash}p{3.1cm} >{\centering\arraybackslash}p{1.2cm} >
{\centering\arraybackslash}p{1.2cm} >
{\centering\arraybackslash}p{1.2cm} >
{\centering\arraybackslash}p{1.2cm} >
{\centering\arraybackslash}p{1.5cm} >
{\centering\arraybackslash}p{1.2cm}}
 \toprule
 Model & Length & Form & Lemma & Lemma + Form & Un-grammatical & Other  \\
 \midrule
Gemma4-26B-A4B & 5 & 42 & 24 & 3 & 24 & 2\\
Qwen3-30B-A3B & 3 & 43 & 9 & 2 & 42 & 1 \\
Qwen3.5-35B-A3B & 3 & 37 & 13 & 3 & 41 & 3\\
 \midrule[\heavyrulewidth]
Gemma4-31B & 6 & 19 & 18 & 3 & 53 & 1 \\
Qwen3-1.7B & 3 & 34 & 4 & 4 & 54 & 1 \\
Qwen3-4B & 2 & 19 & 8 & 1 & 70 & 0 \\
Qwen3-8B & 7 & 19 & 11 & 5 & 56 & 2 \\
Qwen3-14B & 0 & 29 & 4 & 4 & 62 & 1 \\
Qwen3.5-2B & 4 & 19 & 6 & 1 & 70 & 0 \\
Qwen3.5-4B & 3 & 35 & 10 & 1 & 48 & 3 \\
Qwen3.5-9B & 2 & 26 & 14 & 4 & 50 & 4 \\
 \bottomrule
\end{tabular}

b) \begin{tabular}{ >{\centering\arraybackslash}p{3.1cm} >{\centering\arraybackslash}p{1.2cm} >
{\centering\arraybackslash}p{1.2cm} >
{\centering\arraybackslash}p{1.2cm} >
{\centering\arraybackslash}p{1.2cm} >
{\centering\arraybackslash}p{1.5cm} >
{\centering\arraybackslash}p{1.2cm}}
\toprule
Gemma4-26B-A4B & 5 & 59 & 16 & 3 & 10 & 7\\
Qwen3-30B-A3B & 8 & 37 & 17 & 6 & 26 & 6 \\
Qwen3.5-35B-A3B & 13 & 42 & 12 & 2 & 29 & 2 \\
\midrule[\heavyrulewidth]
Gemma4-31B & 4 & 53 & 15 & 5 & 14 & 9 \\
Qwen3-1.7B & 3 & 45 & 9 & 4 & 38 & 1 \\
Qwen3-4B & 5 & 28 & 10 & 7 & 45 & 5 \\
Qwen3-8B & 5 & 41 & 16 & 3 & 30 & 5 \\
Qwen3-14B & 3 & 46 & 14 & 2 & 32 & 3 \\
Qwen3.5-2B & 7 & 44 & 4 & 5 & 36 & 4 \\
Qwen3.5-4B & 6 & 39 & 7 & 5 & 39 & 4 \\
Qwen3.5-9B & 4 & 46 & 20 & 1 & 24 & 5 \\
 \bottomrule
\end{tabular}
\caption{A random sample of 50 errors per Estonian (a) and Swedish (b) random test set aggregated by model. Length refers to cases where the model generated a different number of words than expected. Form refers to generations that were different forms of the correct lemma. Lemma refers to correct forms of a different lemma than expected. Lemma + Form means that neither the lemma nor the form matched the input. Ungrammatical refers to generations that are not valid words. Other includes all other cases, such as parsing errors.}
\label{table:error_analysis}
\end{center}
\end{table*}

\begin{figure}[!h] 
    \centering
    \includegraphics[width=1\textwidth]{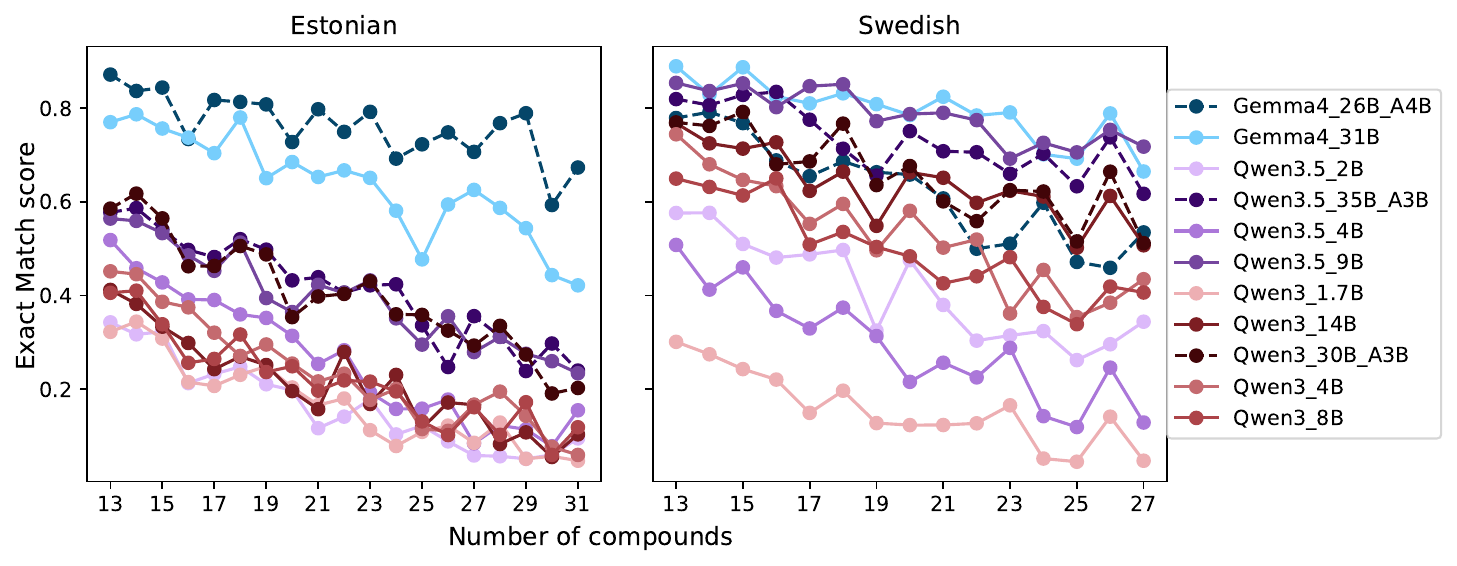}
    \caption{\label{fig:productivity}Exact Match on the productivity split by sequence length.}
\end{figure}

\begin{figure*} 
    \centering
    \includegraphics[width=1\textwidth]{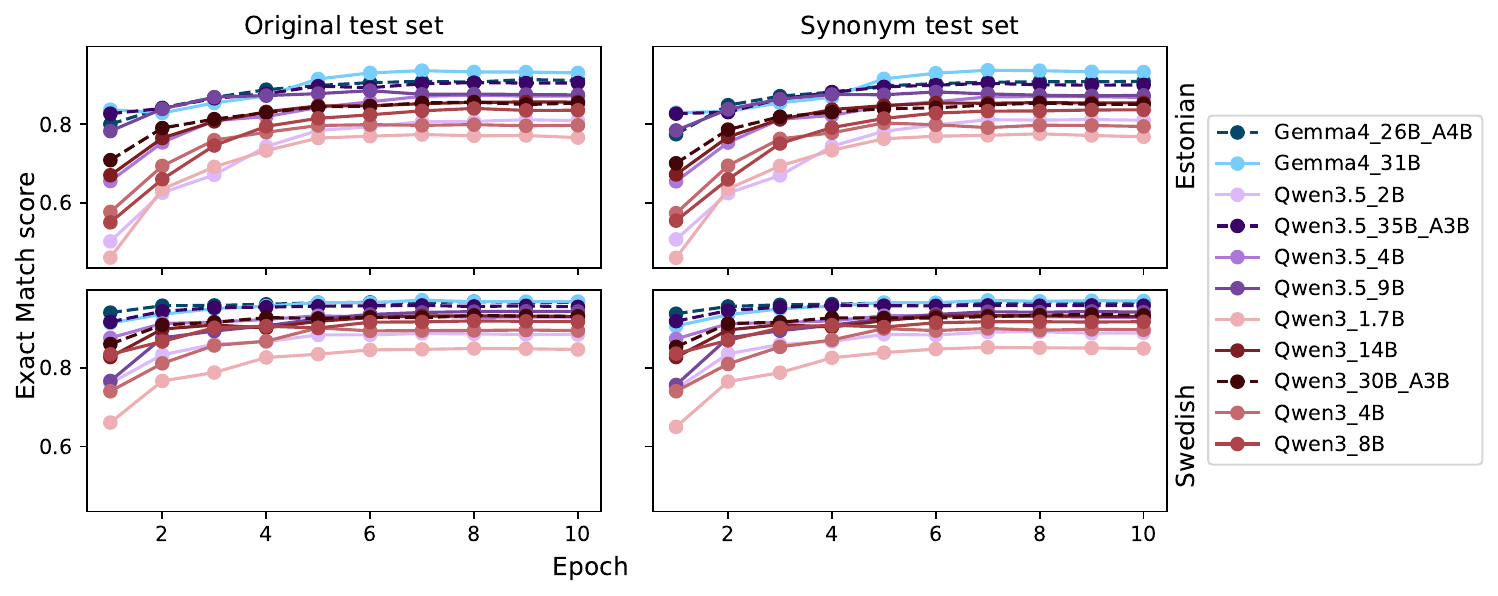}
    \caption{\label{fig:sub}Exact Match per epoch on the substitutivity split.}
\end{figure*}

\begin{figure*} 
    \centering
    \includegraphics[width=1\textwidth]{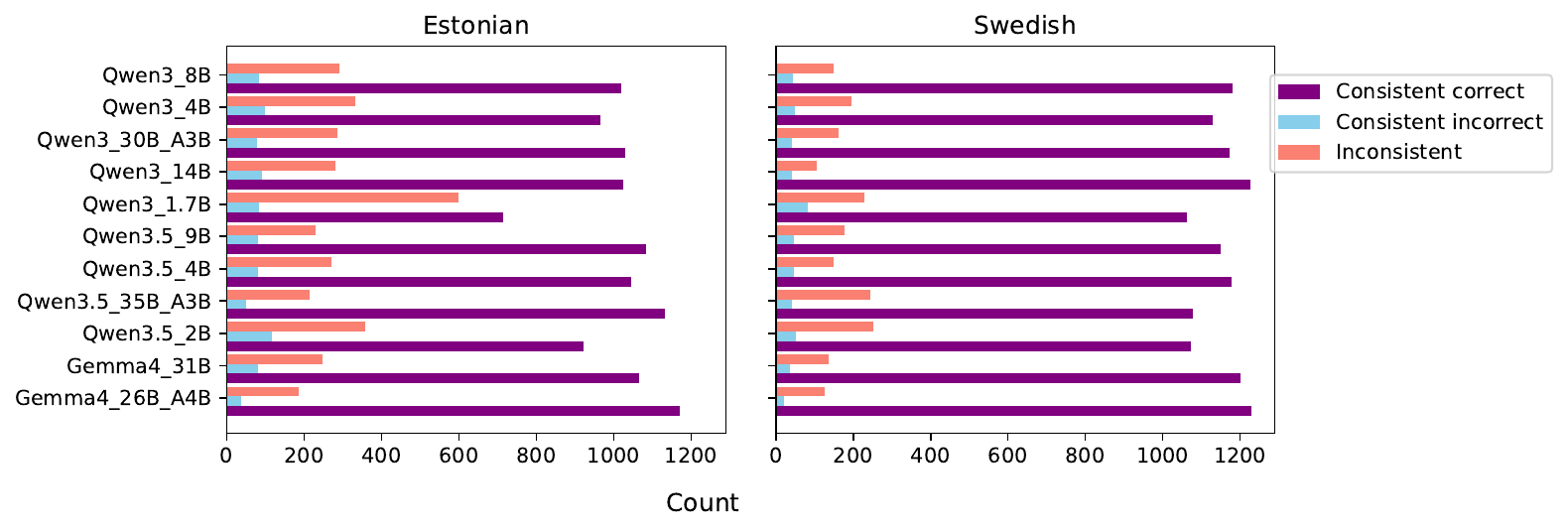}
    \caption{\label{fig:localism}Number of consistent correct, consistent incorrect and inconsistent generations in the localism split.}
\end{figure*}

\begin{figure*} 
    \centering
    \includegraphics[width=1\textwidth]{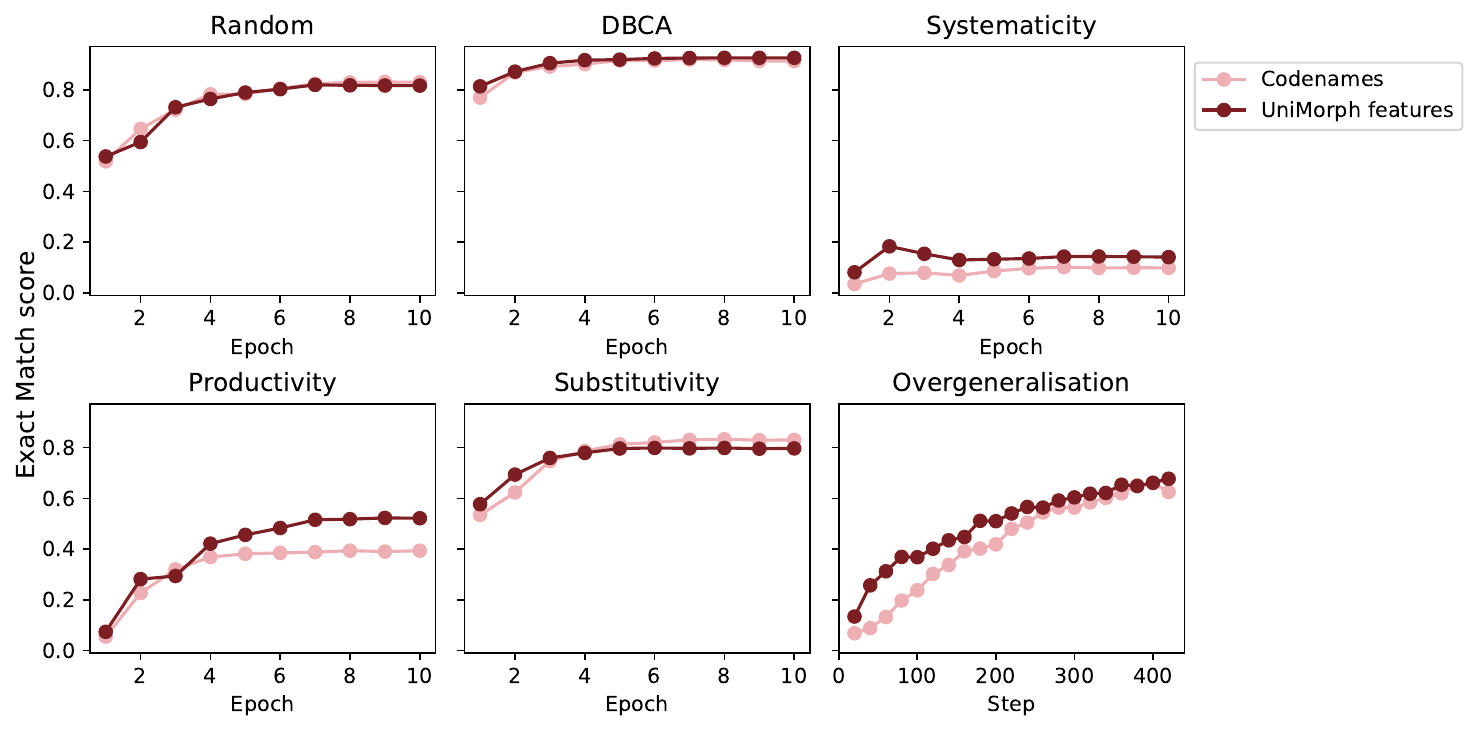}
     \caption{\label{fig:codenames}Exact Match scores per data split using UniMorph features \textit{versus} codenames on Estonian data. Qwen 3 4B was used for these experiments.}
\end{figure*}

\end{document}